\pdfoutput=1
\documentclass{article}
\usepackage[preprint]{tmlr}

\usepackage{times}
\usepackage{graphicx}
\usepackage[a4paper,margin=1in,footskip=0.25in]{geometry}
\usepackage[utf8]{inputenc}
\usepackage[T1]{fontenc}
\usepackage{hyperref}
\usepackage{url}
\usepackage{booktabs}
\usepackage{amsfonts}
\usepackage{nicefrac}
\usepackage{microtype}
\usepackage{xcolor}
\usepackage{bm}
\usepackage{tcolorbox}
\usepackage[makeroom]{cancel}
\usepackage{natbib}
\usepackage{amsmath}
\usepackage{svg}
\usepackage{enumitem}
\usepackage{subcaption}
\usepackage{float}
\usepackage{multirow}
\usepackage{makecell}

\newcommand{\bX}{\bm{X}}
\newcommand{\bH}{\bm{H}}

\newcommand{\br}{\bm{r}}

\newcommand{\bu}{\bm{u}}

\newcommand{\query}{\bm{q}}

\newcommand{\bh}{\bm{h}}

\usepackage{xspace}

\newcommand{\group}{\bm{X}}
\newcommand{\hgroup}{\bm{H}}

\usepackage{listings}
\usepackage{xcolor}
\usepackage{parskip}
\usepackage{wrapfig}
\lstdefinestyle{lfd}{
  language=Python, basicstyle=\ttfamily\scriptsize,
  commentstyle=\itshape\color{gray}, keywordstyle=\bfseries,
  columns=fullflexible, keepspaces=true, frame=single,
  framerule=0.3pt, xleftmargin=14pt, xrightmargin=4pt,
  numbers=left, numberstyle=\tiny\color{gray}, numbersep=6pt,
  aboveskip=2pt, belowskip=2pt, showstringspaces=false}
\hypersetup{%
    pdfborder = {0 0 0},
    colorlinks,
    citecolor=blue,
    linkcolor=blue,
}

\title{
\centering
Block Recurrent Full-Bandwidth Transformer
}

\author{
\centering
{\name Max Yu\textsuperscript{1,*},
\name Zheyang Xiong\textsuperscript{2},
\name Xi Wang\textsuperscript{3,*}
}
\\[0.5em]
{\normalfont
\begin{tabular}{@{}c@{\quad}c@{\quad}c@{}}
\textsuperscript{1}Independent Researcher &
\textsuperscript{2}University of Wisconsin--Madison &
\textsuperscript{3}Johns Hopkins University
\\[0.2em]
{\small\texttt{waxhn@yahoo.com}} &
{\small\texttt{zheyang@cs.wisc.edu}} &
{\small\texttt{xidulu@gmail.com}}
\end{tabular}
}
\\[0.5em]
{\normalfont\small
\textsuperscript{*}Corresponding authors.
}
}

\date{December 2026}

\begin{document}

\maketitle

\begin{abstract}
Full-Bandwidth Transformer (FBT) feeds each position's final hidden state back into the next position, improving generation quality at practically no cost when decoding token by token. But this same recurrence makes token scoring sequential, so speculative decoding cannot verify drafts in parallel in one forward pass.
We propose the Block Recurrent Full-Bandwidth Transformer (Block FBT), where we partition sequences into small blocks, and every position reads all latents before its block through attention. Block FBT keeps latent recurrence across blocks but removes it within each block, so one forward pass verifies a block of drafts exactly.
Block FBT is trained on random blocks, and during inference we dynamically partition the sequence according to the accepted drafts.
We pretrain and fine-tune transformers, FBT, and Block FBT at 196M and 897M parameters and evaluate them on GSM8K, MATH-500, and held-out OpenMathInstruct-2 problems.
Under serial decoding (i.e., one token at a time), Block FBT nearly matches the accuracy of standard FBT.
Under speculative decoding, the 897M Block FBT achieves about the same 1.6--2.9 times speedup as a standard transformer with 4 drafts, compared to serial decoding.
It loses a bit of accuracy, 0.6 and 1.9 points with 2 and 4 drafts, due to the reduced latent feedback, but still wins over a standard transformer without latent feedback.
In contrast, standard FBT loses 5--11 points unless it adds a pipelined correction pass, which raises its compute per token by about 70\% and hurts throughput at larger batch sizes.
\end{abstract}

\section{Introduction}
Full-Bandwidth Transformer~\citep[FBT;][]{wang2026fullbandwidthtransformer} and related approaches~\citep{fan2021addressing,cai2026t,hao2026p2n,huang2026latent,bytedance2026recycler} introduce RNN-style recurrence by feeding each position's deep-layer latent state into a shallow layer at the next position (Figure~\ref{fig:std-vs-block-fbt}a).
The transformer stack acts as a state-transition function, mapping the current token and previous latent state, together with the attention context, to a new latent state.
This continuous latent feedback improves generation quality with negligible overhead at inference.

The same recurrence forces FBT to score a sequence one position at a time.
A standard transformer can score a given sequence in one forward pass, whereas FBT must compute each position's deep latent state before evaluating the next.
This breaks speculative decoding, whose speedup relies on verifying several drafts in a single forward pass~\citep{pmlr-v202-leviathan23a,chen2023accelerating}.
Verified without their latents, drafts cost FBT 5--11 points of accuracy in our experiments.
Prior works~\citep{huang2026feedbackshortcutspeculativedecoding,agrawal2026feedback} verify drafts using two forward passes of Jacobi iteration to \emph{approximate} the true score.
To alleviate the extra forward call from the second pass, they use one pass for the initial draft verification and acceptance, and then pipeline the second pass with the next round's verification, which refines the KV cache and removes drafts without consensus.
These approaches add extra computation to every forward pass and hurt throughput significantly at large batch sizes (Figure~\ref{fig:tradeoff-sft}d). The correction process also reduces the number of accepted tokens per unit of compute (Section~\ref{sec:main-results}).

In this paper, we propose the \emph{Block Recurrent Full-Bandwidth Transformer} (Block FBT), which replaces per-token recurrent latent feedback with feedback only between blocks (Figure~\ref{fig:std-vs-block-fbt}b).
We partition a sequence into blocks of a few tokens and remove the latent feedback within each block, so one forward pass computes the \emph{exact} distribution at every position in a block.
Recurrence remains across blocks, as every position reads the final hidden states of all earlier blocks through a learned attention layer.
We train on random blocks so the model supports both serial decoding, one token per forward, and whatever blocks a drafter produces.

Block FBT thus supports speculative decoding.
Each speculative round forms one candidate block, whose drafted tokens all read the \emph{same latents}, those before the block.
One forward pass verifies it with no positions recomputed, and the accepted prefix becomes the actual block.
Verification is exact given the blocks, since the drafts are scored with Block FBT's own exact distributions.
However, unlike standard speculative decoding, whose output depends only on the verifier, Block FBT's output also depends on the drafter, through how many drafts it proposes and how many are accepted.
In particular, accepted drafts set the block boundaries, and the blocks change Block FBT's conditionals.
Hence we sample from a distribution with dynamic block sizes, decided jointly by the model and the drafter (Section~\ref{sec:dynamic-blocks}).
We empirically observe that blocks tend to end at high-entropy tokens, and that the dynamic blocks give a lower loss than random or evenly sized blocks of the same mean size (Section~\ref{sec:block-ends}).
The gains from latent feedback nonetheless hold across drafters (Section~\ref{sec:drafters}).

We pretrain and fine-tune transformers, FBT, and Block FBT at 196M and 897M parameters, and evaluate them on GSM8K, MATH-500, and held-out OpenMathInstruct-2 problems. Under speculative decoding with 4 drafts per block, Block FBT loses 1.9 points of its accuracy under serial decoding on average, and without a correction pass it stays the most accurate model, 2.4 points ahead of the transformer at 196M and 0.8 at 897M. An ablation shows that letting the drafts read earlier latents does the most to keep its speculative decoding close to its serial decoding (Section~\ref{sec:remaining-gap}). With serial decoding, Block FBT comes close to FBT, keeping 84\% of FBT's gain over the transformer at 196M and matching FBT at 897M, though its loss there is $1.1\times10^{-3}$ bits per byte higher. On one H100, speculative decoding speeds Block FBT up 1.6--2.9 times over its serial decoding, as much as it speeds up the transformer (1.6--2.8 times).

\section{Background}
\subsection{Speculative Decoding}\label{sec:sd_bg}

\begin{figure}[!t]
    \centering
    \includegraphics[width=.95\linewidth]{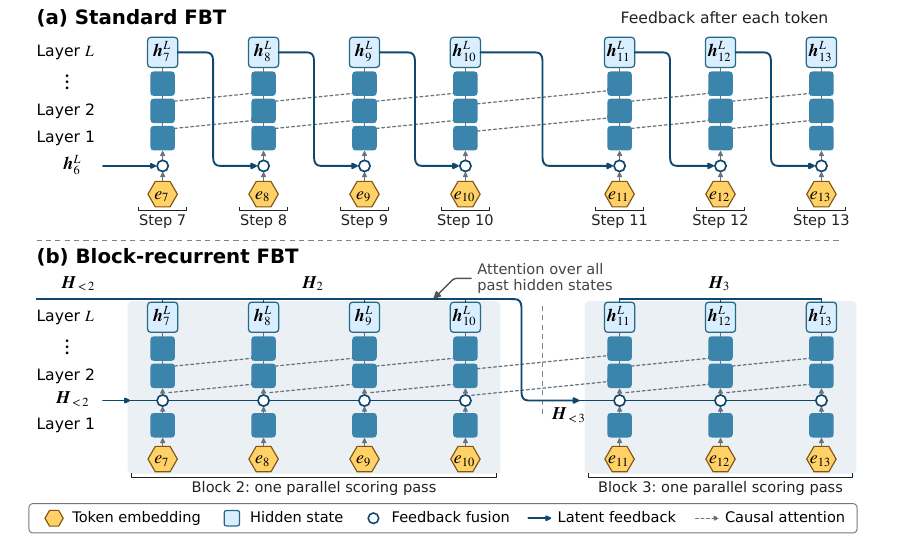}
    \caption{\textbf{Standard vs.\ block-recurrent FBT.} Standard FBT employs \emph{per-token} recurrence by feeding the previous position's hidden state into the next one's input, restricting parallel likelihood evaluation and verification of multiple tokens.
    Block-recurrent FBT relaxes the recurrence to the block level, where tokens inside each block depend only on hidden states before the current block ($\hgroup_{<g}$), enabling parallel verification within the block.
    }
    \label{fig:std-vs-block-fbt}
\end{figure}

During prefill, a transformer generates the KV cache and top-layer latent for every position in one forward pass; in contrast, autoregressive decoding needs one forward pass per token.
Speculative decoding~\citep{pmlr-v202-leviathan23a,chen2023accelerating} lets a cheap \emph{drafter} propose $\gamma$ tokens after the text $x_{<t}$, sampling $y_i\sim q_i=q(\cdot\mid x_{<t},y_{<i})$, and the target model, the \emph{verifier}, scores them in one forward pass, giving $p_i=p(\cdot\mid x_{<t},y_{<i})$ for $i=1,\ldots,\gamma+1$. Speculative sampling checks the drafts from left to right and accepts $y_i$ with probability $\min\{1,p_i(y_i)/q_i(y_i)\}$. At the first rejection it samples a replacement from the residual distribution $p'_i\propto[p_i-q_i]_+$ and discards the remaining drafts, and if all $\gamma$ drafts are accepted it samples one more token from $p_{\gamma+1}$. Each round thus writes between one and $\gamma+1$ tokens, and the text is distributed exactly as when sampling from $p$ token by token. This requires the verifier to give the target model's exact conditionals at every drafted position, in one parallel forward pass.

The speedup comes from decoding being bound by memory bandwidth. A forward pass over $\gamma+1$ positions reads the weights once, as a single decoding step does, and so it also takes about as long. As batch sizes grow, decoding gradually becomes bound by compute, so speculative decoding speeds it up less, since the extra drafted positions add compute.

\subsection{Full-Bandwidth Transformer}\label{sec:fbt_bg}

Denote an input sequence as $\{x_t\}_{t=1}^{T}$ and its corresponding top-layer latent states as $\{\bh_t\}_{t=1}^{T}$, where position $t$ reads $x_t$ and predicts $x_{t+1}$.
A standard decoder-only transformer models the joint distribution autoregressively
\begin{equation}\label{eq:std_transformer_likelihood}
    p(x_{1:T}) = p(x_1) \prod_{t=1}^{T-1} p(x_{t+1} \mid x_{\le t}).
\end{equation}

Notably, despite the autoregressive form, the actual likelihood computation can be performed \emph{in parallel} across all positions, as the conditional distribution $p(x_{t+1} \mid x_{\le t})$ for all $t$ is available at the same time through attention masking.

Full-Bandwidth Transformer~\citep[FBT, Figure~\ref{fig:std-vs-block-fbt}a;][]{wang2026fullbandwidthtransformer}, on the other hand, introduces a sequential dependency between the conditional distributions at different positions. In particular, it adds latent feedback between positions
\begin{equation}\label{eq:fbt_likelihood}
    p(x_{1:T}) = p(x_1) \prod_{t=1}^{T-1} p(x_{t+1} \mid x_{\le t}, \bh_{t-1}), \qquad \bh_0 = \mathbf{0}.
\end{equation}
The conditional distribution at position $t$ therefore requires the previous position to go through the full transformer stack (to acquire $\bh_{t-1}$).

Evaluating this recurrence position by position would make training sequential. FBT instead trains with \textit{Jacobi iterations} over the whole sequence. The first pass is the plain transformer, and each later pass feeds every position $t$ the state $\bh_{t-1}$ from the previous pass, with all positions computed in parallel. Each pass carries the latents one step further along the sequence, and a few passes (3--4) are observed to be sufficient in practice.
The loss combines the next-token losses of all passes, with gradients back-propagating through all of them.

\paragraph{FBT breaks speculative decoding} When decoding one token at a time, FBT's latent feedback recurrence introduces no extra cost, as the previous latent is already there and the only extra operation, the fusion of the latent and the embedding, has negligible cost.
However, the induced sequential dependence breaks compatibility with speculative decoding: now the base model, i.e., the verifier, can no longer evaluate all drafted tokens' likelihoods in one forward pass; instead, it requires one forward pass for each drafted token, degrading the runtime back to standard decoding.
This motivates us to build an alternative version of FBT that is more compatible with speculative decoding.

\section{Block Recurrent FBT}\label{sec:method}

To resolve the compatibility issue with speculative decoding, we propose Block FBT (Figure~\ref{fig:std-vs-block-fbt}b).
The central idea is to split an input sequence into small consecutive blocks and to pass recurrent latent feedback only \emph{between} blocks.
The shallow layers of each block attend to the deep-layer latents of all tokens before the block.
Tokens inside a block do \emph{not} feed latents to each other, so their likelihoods can be evaluated in parallel.
This design supports speculative decoding: the drafted tokens are viewed as a block that can be verified in parallel across positions, while maintaining the expanded continuous feedback channels.

Formally, we denote the token blocks by $\mathcal{G} = \{\group_{g}\}_{g=1}^G$, where each block contains one or more consecutive tokens. We denote the hidden states inside each block as $\bm{H}$.
The joint distribution then factorizes as
\begin{align}\label{eq:block-dist}
   &p(x_{1:T} \mid \mathcal{G}) = p(x_1)\prod_{g=1}^G p(\group_g \mid \group_{<g}, \hgroup_{<g}),~~\text{where}~~ p(\group_g \mid \group_{<g}, \hgroup_{<g}) = \prod_{t=s_g}^{s_g + |\group_g| - 1} p(x_{t+1} \mid x_{\le t}, \bh_{<s_g}),\\
   &\quad s_g~\text{denotes the first index in block }~g, ~~|\group_g|~\text{denotes the block size, and the factor for}~t=T~\text{is dropped}. \nonumber
\end{align}

Varying the block size interpolates between a standard transformer and a standard FBT:
\begin{itemize}[leftmargin=*, topsep=0pt, parsep=0pt, itemsep=1.5pt]
    \item When a single block covers the whole sequence ($G=1$), we recover the plain transformer with no latent feedback (Eq.~\eqref{eq:std_transformer_likelihood}).
    \item When the block size becomes 1 ($G=T$, $\group_t = \{x_t\}$), we recover a standard FBT (Eq.~\eqref{eq:fbt_likelihood}).
\end{itemize}

The full pseudocode for the training and inference of Block FBT is shown in Figure~\ref{fig:pseudocode_ours}.

\subsection{Latent Attention for Cross-Block Feedback}\label{sec:latent-attention}
\begin{figure}[t]
    \centering
    \begin{subfigure}[b]{0.468\linewidth}
        \includegraphics[width=\linewidth]{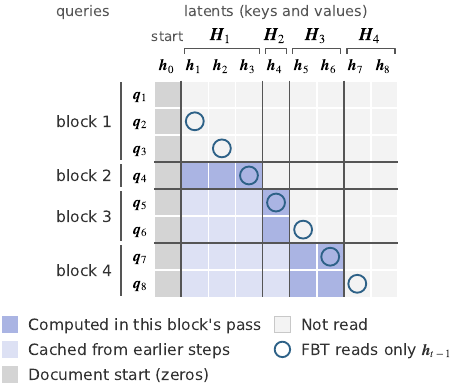}
        \caption{Latent attention mask}
        \label{fig:latent-mask}
    \end{subfigure}\hfill
    \begin{subfigure}[b]{0.507\linewidth}
        \includegraphics[width=\linewidth]{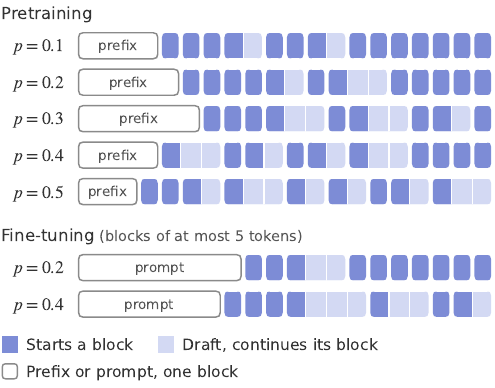}
        \caption{Example training blocks}
        \label{fig:random-blocks}
    \end{subfigure}
    \caption{Positions in a block read the same past latents and none from their own block (a), and training draws the blocks at random (b), so that Block FBT can handle the blocks a drafter produces at inference. (a) Row $t$ is the query $\query_t$ at position $t$, and column $s$ the latent $\bh_s$, the final-layer state at position $s$ ($\bh_0$ is the zero sink). (b) Example documents, each drawing its own $p\sim U(0,\frac{1}{2})$ (Section~\ref{sec:training}).}
    \label{fig:mask-and-blocks}
\end{figure}

To implement our proposed block recurrence in Eq.~\eqref{eq:block-dist}, we inject previous hidden states into the current block's residual (denoted as $\bu_t$) via a learned cross-attention.
Specifically, for position $t$ in block $g$,
\begin{equation}
    \br_t = W_O\,\mathrm{Attn}\big(\boldsymbol{q}_t,\ \{W_K\bh_s\}_{s<s_g},\ \{W_V\bh_s\}_{s<s_g}\big),
    \qquad \boldsymbol{q}_t = W_Q\,\mathrm{norm}(\boldsymbol{u}_t),
\end{equation}
and $\br_t$ is added to $\boldsymbol{u}_t$, the residual stream.
Additionally, we apply RoPE and QK norm over the latent attention's positions, combined with a zero key and value at the start acting as a sink~\citep{xiao2024efficient,miller2023attention}.
$W_O$ is initialized to zero, so training starts from the plain transformer.

While FBT injects latents into the \emph{input layer} together with the input embedding, we choose $\bu_t$ as the \emph{second layer} (i.e., the one after the first layer) for Block FBT.
The second-layer residual allows for more expressive attention queries than the input layer, where the residual is just the token embedding, so the query cannot depend on the context.
Our ablation study in Appendix~\ref{app:alt-src-dst-feedback} confirms that feeding the latent into layer 2 works better than feeding it into the input layer or the third layer at every size we tried (Table~\ref{tab:feed-layers}).
We also tried other feedback schemes, such as feeding each block the last latent of the previous block or a summary of the previous block, and found that the proposed attention over all earlier latents works best (Table~\ref{tab:block-schemes}).

\paragraph{Implementation and cost} We implement the latent attention as one attention call with a customized block attention mask (Figure~\ref{fig:latent-mask}) in FlexAttention~\citep{dong2025flexattention}, so all blocks read their past latents \emph{in parallel} within each training pass (Section~\ref{sec:training}).
For each forward pass, it adds the overhead of one attention sublayer (without an MLP) and one extra layer of KV cache during decoding.
This makes Block FBT's serial decoding (i.e., one token at a time) about 4--6\% slower than that of a transformer and standard FBT (Section~\ref{sec:main-results}).
However, the earned speculative decoding compatibility makes up for it.

\begin{figure}[!t]
\begin{minipage}[t]{0.49\textwidth}
\begin{lstlisting}[style=lfd, xleftmargin=1.5em, caption={One training step with $k$ passes.}, label={lst:ours-train}]
def latent_read(x, S, mask):  # -> [T, D]
    q = rope(qk_norm(rmsnorm(x) @ W_q))
    k = rope(qk_norm(S @ W_k))
    return attn(q, k, S @ W_v, mask) @ W_o

e = embed(tokens)        # [T, D]
x = layer_1(e)           # run once
h = layers_2_to_L(x)     # pass 1, no loss
drops = random_drops()   # same every pass
for _ in range(k - 1):   # parallel in T
    h = h + uniform(-delta, delta)  # jitter
    S = shift_right(h)   # slot t: h[t-1]
    plain = random_prefix() | drops
    f = last_fed(plain)[:, None]  # [T, 1]
    mask = same_doc & (arange(T) <= f)
    r = latent_read(x, S, mask)
    r = where(f == doc_start, 0, r)
    h = layers_2_to_L(x + r)
    loss += ntp_loss(h) / (k - 1)
\end{lstlisting}
\end{minipage}\hfill
\begin{minipage}[t]{0.49\textwidth}
\begin{lstlisting}[style=lfd, xleftmargin=1.5em, caption={Speculative decoding at inference.}, label={lst:ours-inference}]
h = model(embed(prompt)) # plain prefill
S = list(h)         # past-block latents
x = prompt + [sample(lm_head(h[-1]))]

while not done(x):
    drafts, draft_probs = mtp_draft(x, gamma)
    h = model(
        embed([x[-1]] + drafts), S
    ) # one parallel scoring pass
    p = softmax(lm_head(h))
    n, tok = spec_sample(drafts, p, draft_probs)
    S.extend(h[:n + 1]) # seed + accepted drafts
    x.extend(drafts[:n] + [tok])
\end{lstlisting}

\begin{lstlisting}[style=lfd, xleftmargin=1.5em, caption={Changes to Listing~\ref{lst:ours-train} for fine-tuning.}]
k = 3                     # every step
prompt = is_prompt(tokens)  # [T] bool
drops = random_drops()
drops &= ~(prompt | shift_right(prompt))
plain = prompt | drops    # no prefix mixin
loss += ntp_loss(h, solution) / (k - 1)
\end{lstlisting}
\end{minipage}
\caption{Training and inference pseudocode for Block FBT, with jitter noise, prefix mixin, and the latent read's document mask included. Serial decoding uses $\gamma=0$.}
\label{fig:pseudocode_ours}
\end{figure}

\subsection{Block FBT at Inference Time}\label{sec:dynamic-blocks}

At inference time, Block FBT supports both \textbf{serial} and \textbf{speculative} decoding.
With \textbf{serial} decoding, the block size is $1$, and we generate one token each step, similar to standard FBT.
With \textbf{speculative} decoding, we rely on a drafter to propose $\gamma >0$ tokens, which form a candidate block together with the last written token.
Since all positions in the block read the same latents, one forward pass verifies the drafts exactly.
Depending on the number of drafts accepted, the block is then cut to its accepted prefix, which forms the actual block of size between $1$ and $\gamma + 1$, and later blocks read its latents.
The full procedure is shown in Listing~\ref{lst:ours-inference}.

\paragraph{Block FBT's distribution is drafter-dependent}
In standard speculative decoding, the verifier alone decides the distribution from which tokens are drawn, \emph{independent} of the drafter.
Block FBT's distribution instead depends on the drafter. To be precise, the latents each token reads depend on the block layout, which is decided by the number of proposed and accepted drafts.\footnote{Technically, fixed blocks would make the distribution drafter-independent, but a rejected draft would no longer end its block, costing an extra forward pass while later tokens keep reading stale latents. They also decode fewer tokens per forward (Appendix~\ref{app:fixed-blocks}) and have a higher loss at the same mean size (Section~\ref{sec:block-ends}).}

\paragraph{Block FBT samples from a mixture distribution} Formally, given a sequence of $T$ tokens $x_{1:T}$, denote the distribution over its possible partitions as $K_q(\mathcal{G}\mid x_{1:T})$, the probability that speculative decoding with drafter $q$ splits it into the blocks $\mathcal{G}$.
Block FBT then samples from the following mixture
\begin{equation}
    p_q(x_{1:T}) = \sum_{\mathcal{G}\in\mathcal{P}} K_q(\mathcal{G}\mid x_{1:T})\,p(x_{1:T}\mid\mathcal{G}) = \mathbb{E}_{\mathcal{G}\sim K_q(\cdot\mid x_{1:T})}\big[p(x_{1:T}\mid\mathcal{G})\big],
    \label{eq:spec-mixture}
\end{equation}
where $\mathcal{P}$ is the set of all ways to split the positions into consecutive blocks and $p(x_{1:T}\mid\mathcal{G})$ is the block-recurrent likelihood of Eq.~\eqref{eq:block-dist}. Appendix~\ref{app:spec-dist-derive} derives $K_q$ and the mixture.
Although $p_q$ depends on the drafter, the gains from latent feedback are mostly agnostic to it, as nearly all drafters we tried give the same loss at the same tokens per forward across different values of $\gamma$ (Section~\ref{sec:drafters}).

\paragraph{Dynamic blocks as adaptive compute}
The model and drafter thus decide together how many tokens can be covered with one latent feedback step.
A block grows only while its drafts are accepted, and drafts are rejected mostly at high-entropy tokens~\citep{zhang2025svip,agrawal2024adaedl}, which in reasoning are often the forks that steer the solution~\citep{wang2025beyond8020}.
Long blocks thus form over predictable tokens, which are also the ones that need the latents least (Section~\ref{sec:block-ends}), so one latent feedback step covers many tokens where stale latents cost little.
As a result, the adaptively generated partition has a lower loss than random partitions of the same mean block size at every number of drafts, whether the block sizes are shuffled or evened out (Figure~\ref{fig:rejection}c).

\subsection{Training of Block FBT}\label{sec:training}

\paragraph{Random block partitions} Block sizes at inference are non-deterministic as they depend on the drafter, so we train on random blocks.
Under the common simplifying assumption of i.i.d. acceptances~\citep{pmlr-v202-leviathan23a}, the number of tokens a round writes follows a geometric distribution capped at $\gamma+1$, so we draw training blocks from the same family, with the acceptance probability varying across documents.
For each document, we first sample $p\sim U(0,m)$. Each position then continues its block as a draft with probability $p$ and starts a new block otherwise (Figure~\ref{fig:random-blocks}), for a mean block size of $\frac{1}{1-p}$, and $\frac{2}{2-m}$ over all blocks.
(Optionally, blocks can be capped at $\gamma+1$ tokens, the most a round of $\gamma$ drafts writes.)
We use $m=\frac{1}{2}$, for a mean block size of $\frac{4}{3}$ with 78\% of blocks a single token, since fewer drafts improve serial decoding but hurt long blocks (Section~\ref{sec:remaining-gap}, Figure~\ref{fig:block-distribution}a).
Appendix~\ref{app:fixed-blocks} also compares training in fixed blocks and with other values of $m$.

\paragraph{Jacobi iteration} Following FBT, we train the model with up to 3 forward passes, where the second and third passes' second layers cross-attend to the previous pass's top-layer latent states, under the sampled partition. The same random partition is used for all passes.

\section{Experiments}\label{sec:experiments}
\subsection{Setup}\label{sec:setup}

We train transformers, FBT, and our Block FBT at two main sizes, 196M (10 layers) and 897M (20 layers), with additional ablation runs at 74M (6 layers) and 126M (8 layers).
Parameter counts include only the base model and exclude FBT's fusion and Block FBT's latent attention parameters (about 1\%).

All three models adapt the architecture and code of nanochat~\citep{nanochat}, including its value embeddings, smear, and backout.
Neither FBT nor Block FBT applies cross-entropy loss on the first pass without latents.
In the FBT baseline, we perform the latent-embedding fusion with an additive gate following~\citet{bytedance2026recycler}, with the latent projection matrix $W_H$ initialized to zero.

\paragraph{Pretraining} We pretrain on ClimbMix~\citep{diao2025climb} with nanochat's recipe, using sequences of 2,048 tokens, 100 tokens per scaling parameter (the transformer's weight matrices and output head; 7.0B tokens at 196M, 43.5B at 897M), Muon for weight matrices and AdamW for the rest, and a learning rate that decays linearly to 5\% over the last 65\% of training. FBT and Block FBT's multi-pass training starts from 66\% of all iterations, so all three architectures share their first 66\% of iterations.
We then train with 2 passes for 28\%, and with 3 over the last 6\%.
Both FBT and Block FBT use FBT's randomized prefix mixin~\citep{wang2026fullbandwidthtransformer}, with the prefix taking half of each document in expectation (Appendix~\ref{app:prefix-mixin} compares other shares), and add uniform noise of $\pm0.02$ to the fed-back states (jitter). Block FBT trains on random blocks, with $p\sim U(0,\frac{1}{2})$ drawn for each document (Section~\ref{sec:training}).

\paragraph{SFT}
After pretraining, we fine-tune each model for one epoch on the 5M-solution split of OpenMathInstruct-2~\citep{toshniwal2025openmathinstruct2}, which includes 2.26B tokens over 4,379 steps, at 0.2 times the pretraining learning rates, with 3\% warmup and a linear decay to zero over the second half. The first 4,096 conversations (4,085 problems) are held out, and the other solutions to their problems are removed from training. The loss is on the solution tokens. FBT and Block FBT train with 3 passes throughout and with the prompt as a single block (so no latent feedback within the prompt), since it is prefilled with plain embeddings at inference. Block FBT's random blocks hold at most 5 tokens in fine-tuning, the most a round of 4 drafts produces.

\paragraph{Drafter} After fine-tuning, we fit each model's drafter with model weights frozen.
The drafter consists of $\gamma{=}4$ multi-token prediction heads in the style of DeepSeek-V3~\citep{deepseekai2025deepseekv3technicalreport}. Each head is one transformer block that reads the previous head's state and the next token's embedding, and is initialized to the identity. We fit the heads with Soft-MTP~\citep{teoh2026multitokenpredictionright} on the training data, with every position fed its latent, for 3,000 steps at 196M and 12,000 at 897M.
For all models, speculative decoding takes $\gamma{=}4$ greedy drafts from the drafter per round and keeps them up to the first that differs from the model's own greedy token.
In Section~\ref{sec:drafters} we experiment with other choices of drafter and find that our performance gains remain.

\paragraph{Evaluation setting} We evaluate the SFT models on GSM8K~\citep{cobbe2021gsm8k}, MATH-500~\citep{hendrycks2021math,lightman2024verify}, and the held-out OpenMath problems with greedy decoding, up to 1,024 tokens.
The prompts are prefilled in one plain forward pass.
For all benchmarks, we measure the Pass@1 accuracy.
We also report the cross-entropy loss evaluated on the first 512 held-out solutions, in bits per byte.
Under speculative decoding, we teacher-force it in the blocks that a greedy drafter gives on each held-out solution, which gives exactly the likelihood that speculative sampling assigns to the solution (Appendix~\ref{app:spec-dist-measure}).

\paragraph{Efficiency metrics} To study the efficiency of each approach, we consider the following metrics.
\begin{itemize}[leftmargin=*, topsep=0pt, parsep=0pt, itemsep=1.5pt]
    \item \textbf{Tokens per forward and compute per token.} A round with $\gamma$ drafts computes $\gamma+1$ positions in one forward pass, the last written token and the drafts, and writes $a+1$ tokens if it accepts $a$ drafts. The proposed drafts thus set the compute and the accepted ones the tokens, for example 5 positions for 3 tokens when 2 of 4 drafts are accepted. Let $\bar a$ be the mean number of accepted drafts per round,
    \begin{align*}
    \text{tokens per forward}&=\frac{\text{tokens generated}}{\text{forward passes}}=\bar a+1,\\
    \text{compute per token}&=\frac{\text{positions computed}}{\text{tokens generated}}=\frac{\gamma+1}{\bar a+1}.
    \end{align*}
    Both are 1 for serial decoding. Pipelined correction also reruns the drafts accepted in the round before, so it computes $\gamma+1+\bar a$ positions per forward.
    \item \textbf{Speedup at varying batch size.} Tokens per forward does not translate directly into throughput, as decoding becomes bound by compute at large batch sizes (Section~\ref{sec:sd_bg}). Tokens per forward thus sets the speedup at small batch sizes and compute per token at large ones.
    An ideal approach should show speedup at least at medium batch sizes rather than only at very small ones.
    We time decoding by its GPU time, the kernel time alone, since our engine's speculative rounds are bound by the host and wall-clock time would measure the engine more than the models. We report each model's throughput relative to the transformer's serial decoding at the same batch size, so every batch size shares one scale.
\end{itemize}

\paragraph{Baselines} Our comparison focuses on illustrating Block FBT's improved benchmark accuracy compared with the standard transformer and the efficiency improvement compared with standard FBT.
To be more specific, we compare Block FBT with the following baselines.
\begin{itemize}[leftmargin=*, topsep=0pt, parsep=0pt, itemsep=1.5pt]
    \item \textbf{Standard transformer} under serial (i.e., token-by-token) and speculative decoding. We expect Block FBT to show improved accuracy compared with the standard transformer, while maintaining comparable efficiency and throughput under speculative decoding.
    \item \textbf{FBT under serial decoding}. We expect it to have the best performance as it uses recurrence most extensively but with the least efficiency, as it does not support speculative decoding.
    \item \textbf{FBT under naive speculative decoding}. It uses one pass for verification, so only the first token in a drafted block includes latent feedback; the rest use plain decoding with no latent.
    It has the same efficiency as standard speculative decoding, but the mixture of positions with and without feedback is a pattern unseen during training.
    \item \textbf{FBT with pipelined correction}~\citep{huang2026feedbackshortcutspeculativedecoding,agrawal2026feedback}. Pipelined correction uses two forward passes for verification to approximate the distribution under feedback. The second pass is pipelined with the verification of the next drafted block to avoid a second forward pass at each step.
    It is observed to show performance on par with serial decoding.
    However, it processes extra tokens per step, and the backtracking reduces the average number of accepted tokens,
    which could cause throughput to degrade more severely at large batch sizes.
\end{itemize}

\begin{figure}[t]
\centering
\includegraphics[width=\linewidth]{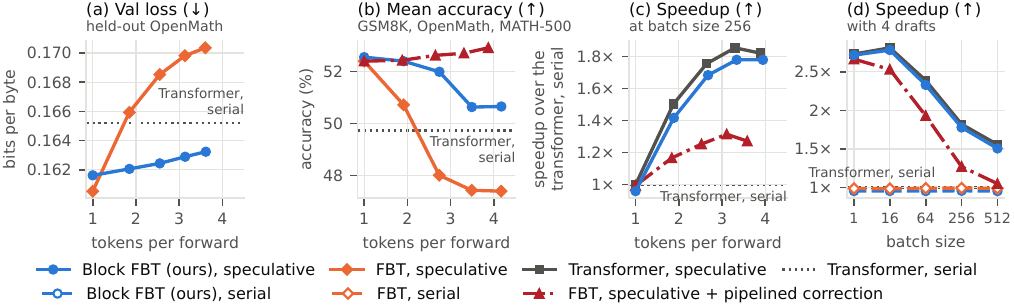}
\caption{\textbf{Under speculative decoding, Block FBT keeps most of its accuracy at nearly the transformer's speed, while FBT keeps its accuracy only with pipelined correction, which slows it down at larger batch sizes.} We compare the 897M fine-tunes, with the drafter capped at 1--4 drafts per block. One token per forward is serial decoding. (a) Loss on 512 held-out OpenMath solutions. (b) Greedy accuracy averaged over GSM8K, OpenMath, and MATH-500. (c, d) GPU-time throughput on one H100 relative to the transformer's serial decoding at the same batch size, timed on GSM8K prompts until the first sequence in the batch has 128 tokens: (c) at batch size 256, against the tokens per forward of the timed prompts, and (d) with 4 drafts, against batch size. Figure~\ref{fig:speed-by-drafts} gives every batch size at 1 to 4 drafts. Pipelined correction (red) computes 0.9--2.7 more positions per forward than speculative decoding alone at 1 to 4 drafts, which limits its speedup at higher batch sizes.
}
\label{fig:tradeoff-sft}
\end{figure}

\subsection{Results}\label{sec:main-results}

\paragraph{Accuracy}
Table~\ref{tab:main-sft} in Appendix~\ref{app:setup} gives each model's accuracy by benchmark.
With serial decoding, Block FBT comes close to FBT. Averaged over the three tasks, it keeps 84\% of FBT's gain over the transformer at 196M and matches FBT at 897M, though its loss there is $1.1\times10^{-3}$ bits per byte higher (Section~\ref{sec:remaining-gap}).
One standard error is at most 2.1 points.

Under speculative decoding, the ranking changes.
Block FBT loses 1.9 points on average at both sizes (at most 4.8, on MATH-500 at 196M) and, without a correction pass, stays the most accurate model on average, 2.4 points ahead of the transformer at 196M and 0.8 at 897M; the transformer is ahead by at most a point on MATH-500 at 196M and on GSM8K at 897M.
FBT loses 3.2--13.4 points and falls below the transformer.
Pipelined correction recovers most of FBT's accuracy, but raises its compute per token to 2.0--2.1, against 1.2--1.3 for speculative decoding alone.
Solution lengths are similar across models and decoding methods (Appendix~\ref{app:setup}).

\paragraph{Speed and accuracy trade-off}
Figure~\ref{fig:tradeoff-sft}a and~b show how accuracy trades off against speed at 897M, with the drafter capped at 1--4 drafts per block.
Block FBT stays within a point of its accuracy under serial decoding at 1--2 drafts and loses at most 1.9 points at 3--4, while FBT loses accuracy as soon as it drafts at all, up to 5.0 points, at the same tokens per forward.
With 2 drafts, Block FBT already decodes 1.6--2.3 times faster than with serial decoding, and at batch sizes of 256 and above within 6\% of its speed with 4 drafts (Figure~\ref{fig:speed-by-drafts}).
The loss tells the same story.
Four drafts raise Block FBT's loss by under half of its lead over the transformer, while a single draft already puts FBT behind the transformer.

\paragraph{Efficiency}
Figure~\ref{fig:tradeoff-sft}c times greedy decoding of the 897M fine-tunes on one H100 at batch size 256, relative to the transformer's serial decoding, and Figure~\ref{fig:tradeoff-sft}d with 4 drafts at batch sizes from 1 to 512, where the transformer's serial decoding runs at 434 tokens per second at batch size 1 and 66,053 at 512. Figure~\ref{fig:speed-by-drafts} in Appendix~\ref{app:setup} gives every batch size with 1 to 3 drafts too.
Block FBT's serial decoding is about 4--6\% slower than the transformer's, and its speculative decoding stays within 4\% of the transformer's with 4 drafts and within 10\% with fewer. Latent attention adds only about 2\% of the transformer's FLOPs, but decoding is bound less by FLOPs than by reading the cache, to which it adds a layer as large as each of the transformer's 20 (Section~\ref{sec:latent-attention}). FBT needs pipelined correction to keep its accuracy, and the extra positions cost little at batch size 1 but more as the batch grows. With 4 drafts, Block FBT without correction is thus 10--43\% faster than FBT with it at batch sizes of 16 and above, and about as fast at batch size 1. Over its own serial decoding, Block FBT speeds up 1.6--2.9 times with 4 drafts, about as much as the transformer.

\section{Analysis}\label{sec:analysis}
\begin{figure}[t]
\centering
\includegraphics[width=\linewidth]{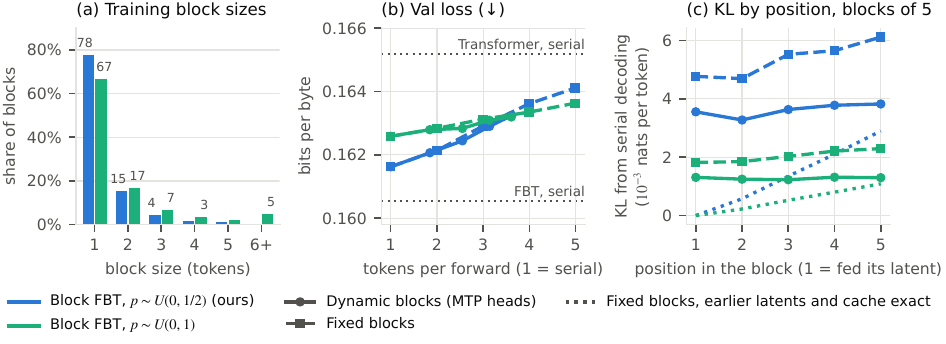}
\caption{\textbf{A random block size distribution during training with more small blocks improves serial decoding (i.e., block size 1) but hurts the performance at larger block sizes, and most of a block's cost comes from the cache that earlier blocks leave.} We compare the 897M Block FBT trained with $p\sim U(0,\frac{1}{2})$ (ours) against one trained with $p\sim U(0,1)$. (a) Block sizes in 3,000 rows of the OpenMath fine-tuning data (prompts left out). (b, c) Loss and KL from serial decoding on 512 held-out OpenMath solutions, in dynamic blocks (those the MTP heads' greedy drafts give, at most 5 tokens) and in fixed blocks. The dotted lines in (c) compute the context token by token, illustrating the impact of context.}
\label{fig:block-distribution}
\end{figure}

\subsection{What Block FBT Gives Up for Speed}\label{sec:remaining-gap}
In Figure~\ref{fig:tradeoff-sft}, we observe Block FBT performs worse than standard FBT at block size one (i.e. serial decoding) and worse than FBT with pipelined correction under larger block sizes.
Block FBT's gap to FBT comes from both training on block-wise feedback v.s. per-token feedback and, at inference, mostly from the keys and values that drafts leave in the cache.

\paragraph{Gap from training time}
At training time, the block distribution changes the decomposition of the gap (Figure~\ref{fig:block-distribution}). Trained with $p\sim U(0,1)$, with half the density on block size over one instead of our $U(0,\frac{1}{2})$'s quarter, the serial part grows to $2.0\times10^{-3}$, and the speculative part shrinks to $0.6\times10^{-3}$, for about the same total.
Training with a distribution with a smaller mean block size thus buys a better serial loss at the price of a KL from serial decoding 2.3--2.8 times as high, so its loss rises faster with tokens per forward, and the two models cross at about 3.5 tokens per forward (b). Our MTP heads decode up to about 4 tokens per forward, where the two are within noise in accuracy and $U(0,\frac{1}{2})$ is ahead on average at 897M, by 1.0 points under serial decoding and 0.2--1.2 points with 1 to 4 drafts. A drafter whose drafts are accepted in longer runs would favor training on more drafts. Pretraining on web text shows the same trade-off (Appendix~\ref{app:fixed-blocks}).

\paragraph{Gap from inference time}
Most of the loss that decoding in blocks adds comes from the keys and values that drafts write. A draft misses the latents of its own block both when it predicts its token and when it writes the keys and values that every later position reads. In fixed blocks of 5, computing the context before each block token by token cuts the KL from $5.35\times10^{-3}$ to $1.38\times10^{-3}$ nats per token, while making only the context's latents exact cuts it to $4.89\times10^{-3}$, and a block's first token, fed its latent, already carries most of the KL (Figure~\ref{fig:block-distribution}c). Pipelined correction, which reruns each accepted draft fed its latent, repairs both and removes nearly all of the KL at every block size, leaving at most $4.6\times10^{-5}$ nats per token, against $0.3$--$0.7\times10^{-3}$ for FBT. The latents a draft cannot read within its own block matter little: on the model's own greedy solutions, reading every latent but the previous token's keeps 89--91\% of the gain from reading them all.

Both of Block FBT's changes to FBT are needed to get here. When we add them to FBT one at a time on web text (Appendix~\ref{app:gain-breakdown-full}), random blocks alone cut the extra loss in a simulated speculative-decoding layout from about $3\times10^{-3}$ to about $1\times10^{-3}$ bits per byte but cost $1.6$--$2.0\times10^{-3}$ in serial decoding, and drafts fed a single vector, such as the last latent before their block, do no better than drafts fed nothing (Appendix~\ref{app:alt-src-dst-feedback}). Only reading the earlier latents through attention keeps most of FBT's gain under speculative decoding.

\begin{figure}[t]
\centering
\includegraphics[width=\linewidth]{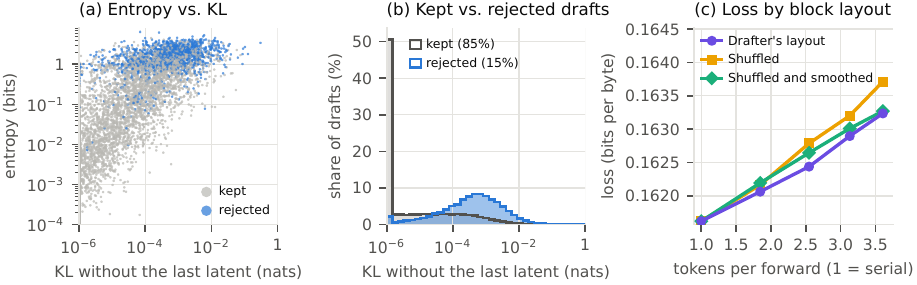}
\caption{\textbf{
The block layout decided by the drafter (Drafter's layout) puts tokens with low latent-feedback-usage together in the same group.
Such a layout also gives a lower loss than other random partitions under the same mean block size.} The drafter is the 897M Block FBT's MTP heads, drafting blocks of at most 5 tokens on 512 held-out OpenMath solutions. (a, b) A draft is kept while it matches the solution's token, as when speculative decoding with greedy drafts writes that solution. The KL is from serial decoding to the prediction of the drafted token without the previous position's latent, with the context computed token by token. In (b) the bins are log-spaced, about six per decade, each group's bars are shares of its own drafts, and the leftmost bin also holds every draft below $10^{-6}$ nats. (c) Loss in the drafter's layout and in random layouts with as many blocks per text (mean of 4 draws).}
\label{fig:rejection}
\end{figure}

\subsection{The Drafter's Block Layout Uses the Latents Efficiently}\label{sec:block-ends}
The drafter sets Block FBT's blocks (Section~\ref{sec:dynamic-blocks}), and we find that it places them relatively efficiently, giving stale latents mostly to tokens that barely need them.
Within a block, the $k$-th position is computed without the latents of the $k-1$ positions before it, so the block sizes fix how many latents are missing, and where the blocks fall decides which tokens miss them.
We compare the drafter's dynamic block layout, the \emph{drafter's layout}, with two random layouts that have the same number of blocks per text, and so the same tokens per forward (Figure~\ref{fig:rejection}c).
In each, we teacher-force the held-out OpenMath solutions, computing each block as decoding would.
\emph{Shuffled} puts the drafter's block sizes in a random order, so it leaves as many latents missing, but on other tokens.
\emph{Shuffled and smoothed} also makes the sizes as even as possible, which leaves up to 18\% fewer latents missing.
The drafter's layout has the lowest loss at every number of drafts, $0.1$--$0.5\times10^{-3}$ bits per byte below shuffled and up to $0.2\times10^{-3}$ below shuffled and smoothed, a lead that is within noise at 3 and 4 drafts.
Per missing latent, its KL from serial decoding is about a fifth lower than in either random layout, $2.1$--$2.2\times10^{-3}$ nats against $2.6$--$2.7\times10^{-3}$.

\paragraph{Easy tokens}
A block grows only while its drafts are accepted, so long blocks form over kept drafts.
Figure~\ref{fig:rejection}a and~b measure how much each drafted token needs the latents, as the KL from serial decoding when its prediction lacks only the previous position's latent.
Kept drafts barely need them, with a median KL of $1.4\times10^{-6}$ nats, and nearly half of them are below $10^{-6}$ (Figure~\ref{fig:rejection}b).
The drafter does not detect this need, but it follows the model's uncertainty, and the tokens that need the latents are also the ones the model is unsure of (Figure~\ref{fig:rejection}a).
At similar uncertainty and position in the block, drafts that need the latents most are rejected only slightly more often, $16.9\%$ for the top fifth against $14.6\%$ for the bottom fifth.
Following the model's uncertainty is thus enough to keep long blocks on tokens where stale latents cost little.

\paragraph{Hard tokens}
Counterintuitively, rejected drafts, which need the latents most, often get the stalest ones.
Their median KL is $4.3\times10^{-4}$ nats, about 300 times that of kept drafts (Figure~\ref{fig:rejection}b).
Speculative decoding learns that a draft is wrong only by rejecting it, which ends its block, so the replacement is predicted at the block's last position and the fresh start goes to the token after it.
For 59\% of rejected drafts, that last position is the stalest of a longer block.
The other 41\% come first in their round, so their block has size 1 and the replacement gets every latent.
A hard token thus gets fresh latents only when it directly follows a block end.

\subsection{Performance Gain Is Drafter-Agnostic}\label{sec:drafters}

\begin{figure}[t]
\centering
\includegraphics[width=\linewidth]{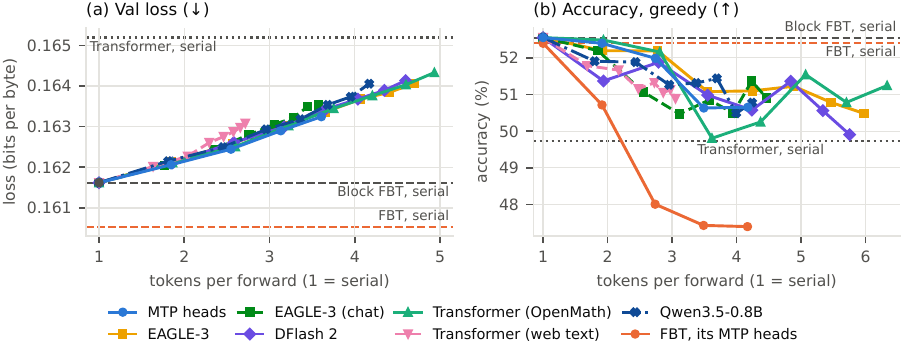}
\caption{
\textbf{Block FBT's gain is agnostic to drafter choice.}
We pair Block FBT's 897M fine-tune with each drafter at 1--7 drafts per round (1--4 for the MTP heads), with serial decoding at 1 token per forward. (a) Loss in bits per byte, teacher-forced on 512 held-out OpenMath solutions in the blocks of greedy drafts. (b) Greedy accuracy averaged over GSM8K, OpenMath, and MATH-500, with FBT and its own MTP heads for comparison. Horizontal lines mark each model's serial decoding.}
\label{fig:drafters}
\end{figure}

Block FBT's output depends on the drafter, but its loss and accuracy at the same tokens per forward barely do. We pair Block FBT with a range of drafters (Figure~\ref{fig:drafters}).
Besides its MTP heads, we fit EAGLE-3~\citep{li2025eagle3} and DFlash~2~\citep{chen2026dflash,inco2026dflash2}, two recent drafters, to a frozen 897M fine-tune on its OpenMath data, and EAGLE-3 also on general chat. Both read the model's internal states. We fit them to the fine-tune trained with $p\sim U(0,1)$ (Section~\ref{sec:remaining-gap}) and reuse them here without refitting. With this model they decode at most 1.6\% fewer tokens per forward than with the model they were fitted to.
We also try a separate 196M transformer, fine-tuned on OpenMath or only pretrained on web text, and Qwen3.5-0.8B~\citep{qwen2026qwen35}, as standalone draft models. Qwen3.5-0.8B has its own tokenizer, so its drafts are Block FBT's tokens of the text it writes.
Each runs with 1 to 7 drafts per round (1 to 4 for the MTP heads).
Nearly all drafters give the same loss at the same tokens per forward, including EAGLE-3 fitted on general chat, and Qwen3.5-0.8B up to about 3 tokens per forward.
The exception is the transformer pretrained only on web text, which never saw math or chat data and splits the text into worse blocks.
It reaches at most 2.7 tokens per forward and costs more loss from about 2 on, since it keeps no drafts in many rounds and makes up for it with a few long blocks. Uneven blocks are what hurt it (Section~\ref{sec:block-ends}).
Greedy accuracy, averaged over the three benchmarks, falls with the number of drafts at about the same rate for every drafter, by at most 2.7 points with up to 7 drafts (a paired standard error of 0.6--0.8 points), against 5.0 points for FBT with its own heads at 4 drafts.

\section{Related Work}
\paragraph{Continuous feedback transformers}
Discrete tokens are the only feedback channels across decoding steps in a standard transformer.
There have been many works attempting to address this limitation by introducing a continuous feedback channel.
The Feedback Transformer~\citep{fan2021addressing} was the first method along this line, letting every layer attend to a memory of all earlier positions, but its training is sequential over positions, limiting its scalability.
Recent works, such as T$^2$MLR~\citep{cai2026t}, P2N~\citep{hao2026p2n}, FBT~\citep{wang2026fullbandwidthtransformer}, the Latent Recurrent Transformer~\citep{huang2026latent}, and Recycler~\citep{bytedance2026recycler}, further utilize Jacobi iterations to make the training parallel over all positions,
and later work varies how and where the latent enters~\citep{cai2026temporal,xiong2026attention,zhang2026whitematter,feng2026recurloop,mozer2026recirculation}.
However, these methods all share the same limitation on compatibility with speculative decoding, a central problem we focus on addressing.
Block FBT's latent attention is closest to the Feedback Transformer's memory, but it reads only top-layer states, at a single layer, and only those before the current block.

\paragraph{Speculative decoding in continuous feedback transformers} Feedback Shortcut~\citep{huang2026feedbackshortcutspeculativedecoding} and the blog post of \citet{agrawal2026feedback} support speculative decoding by verifying drafts without their latents and rerunning the accepted ones in the next forward pass to correct their keys and values, which we compare against as \textit{pipelined correction}. This approach nearly matches the accuracy of serial decoding, but is efficient only at small batch sizes, since every accepted draft is computed twice.
Pipelined correction also poses potential challenges for RL: each token is sampled before its KV cache is refined, so an on-policy trainer cannot easily reconstruct the exact gradients without replaying the decoding.
Block FBT instead relaxes the recurrence condition for native speculative decoding support, where verification requires no approximation and only one forward pass, and a rollout is scored exactly by one forward pass over its block layout and latents (Appendix~\ref{app:spec-dist-derive}).
Feedback Shortcut also feeds latents predicted by the draft model~\citep{teoh2026nextlat} to draft positions, which is an orthogonal method that composes with Block FBT (Appendix~\ref{app:nextlat}).
Separately, Recycler~\citep{bytedance2026recycler} also reports resolving this problem, though, in the tradition of Fermat, the entire discussion consists of a single sentence asserting that it has been solved.

\paragraph{Block-wise models}
Our work factorizes the joint distribution of tokens into a product of block distributions. Many prior works considered a similar idea, but in different contexts.
The Block-Recurrent Transformer~\citep[BRT;][]{hutchins2022blockrecurrenttransformers} lets tokens cross-attend to a fixed-dimension recurrent state from the same depth, updated block by block, where each block is composed of 512 tokens.
However, BRT aims at compressing the history into the state for better long-context modeling, similar to sliding-window attention.
In contrast, Block FBT maintains a latent per token with deep-to-shallow feedback in order to increase expressiveness rather than for better long-context modeling.
Block diffusion language models also generate block by block for decoding speed~\citep{arriola2025block,cheng-etal-2026-sdar,bie2025llada20scalingdiffusionlanguage};
however, the continuous feedback channel in diffusion models only exists across denoising steps, known as self-conditioning~\citep{deschenaux2026loopholing}, rather than feedback across blocks like Block FBT.
Among feedback transformers, the cyclic iteration of WhiteMatter~\citep{zhang2026whitematter} also evaluates groups of tokens in parallel, but only as a faster solver for the exact recurrence in training and prefill. Block FBT changes the model itself, so a single forward pass verifies a block exactly.

\section{Limitations and Future Work}
\paragraph{Scale and domain}
We train models of at most 897M parameters and evaluate them on math after fine-tuning on OpenMathInstruct-2. Whether the results hold for larger models and in other domains, such as code or open-ended chat, remains to be tested.

\paragraph{Gap to FBT in serial decoding}
By design, Block FBT is less expressive under speculative decoding than FBT with serial decoding due to missing latent feedback within a block. The goal is to trade some of FBT's gains for speed.
However, under serial decoding, every block holds one token and no token misses a latent, so in principle Block FBT could match FBT there.
Trained on random blocks, it does not yet. Training on fewer drafts, as we do, narrows the gap but makes long blocks costlier (Section~\ref{sec:remaining-gap} and Appendix~\ref{app:fixed-blocks}).

\paragraph{Architecture optimizations}
The current latent attention architecture has room for further optimization.
We suspect that very local attention over past latents, such as a sliding window of the last 64, can provide the same benefits with a small, fixed-size KV cache.
Even without retraining, reading only the last 64 latents keeps 96--98\% of the gain from reading them all, and the last 16 keep 95\%.
We also suspect that with larger models, a few more layers before the latent query will be better for forming structures like induction heads~\citep{olsson2022induction}. But we did not have the resources to ablate this beyond a 10-layer 196M model (Appendix~\ref{app:alt-src-dst-feedback}).

\paragraph{Speculative decoding in RL} Block FBT trains on random blocks, which keeps it robust to the blocks any drafter produces (Section~\ref{sec:drafters} and Appendix~\ref{app:fixed-blocks}). RL with speculatively decoded rollouts would instead score each rollout in the blocks it was decoded in, so the model would train only on its drafter's blocks and might come to rely on them. If this is a problem, it may be possible to mitigate it by training with a varying $\gamma$, several draft models, or some randomization of the drafting process.

\paragraph{Agentic rollouts} In agentic rollouts, the token stream mixes the model's own output with traces from external tools, such as a search engine or a terminal.
Block FBT could read each tool output as one block, as it already reads the prompt (Section~\ref{sec:setup}), so that a tool trace costs one prefill instead of two or three passes for latent feedback.
Whether this works for long blocks in the middle of a rollout is left to future work.

\section*{Acknowledgements}
This project used no resources from Johns Hopkins University, the University of Wisconsin--Madison, or Amazon. All compute was funded personally by Max Yu.

\bibliographystyle{plainnat}
\bibliography{references}

\clearpage
\appendix
\raggedbottom

\section{The Distribution Sampled with Dynamic Blocks}\label{app:spec-dist}
This section derives the mixture of Eq.~\eqref{eq:spec-mixture}, then shows when teacher-forced passes, which our loss and KL measurements use, measure it exactly and when they bound it.

\subsection{Deriving the Mixture}\label{app:spec-dist-derive}
\textbf{Each written token, accepted draft or replacement, is still drawn from $p_t$, so the drafter only decides where blocks end.} A draft $y\sim q_t$ is accepted with probability $\min\{1,p_t(y)/q_t(y)\}$, so it is accepted and equals $v$ with probability $\min\{p_t(v),q_t(v)\}$. A rejection writes a sample from the residual distribution $\propto[p_t-q_t]_+$, which supplies the rest, so
\begin{equation}
    P(x_t=v) = \underbrace{\min\{p_t(v),q_t(v)\}}_{\text{draft accepted}} + \underbrace{[p_t(v)-q_t(v)]_+}_{\text{draft rejected and replaced}} = p_t(v).
\end{equation}
An accepted draft continues its block, while a replacement starts the next one, as does the token after $\gamma$ accepted drafts (where $\gamma$ is the maximum number of drafts per round). Given the written token $v$, the block continues with probability
\begin{equation}
    \kappa(v; p,q) = P(\text{draft accepted} \mid x=v) = \frac{\min\big(q(v),\,p(v)\big)}{p(v)} = \min\!\left(1,\ \frac{q(v)}{p(v)}\right).
\end{equation}
Since $p_t$ is read off $\bh_{t-1}$, it does not depend on whether $t$ itself starts a block, so $x_t$ is drawn before its block is decided. With $s_g$ the first position of block $g$, the joint distribution becomes the following.
\begin{align}
    p_q(x_{1:T},\mathcal{G}) &= \prod_{g=1}^{G} p(\bX_g \mid \bX_{<g}, \bH_{<g})\, K_q(\bX_g \mid \bX_{<g}, \bH_{<g}),\\
    \text{where}\quad K_q(\bX_g \mid \bX_{<g}, \bH_{<g}) &= \big(1-\kappa_{s_g}\big)\prod_{t=s_g+1}^{s_{g+1}-1}\kappa_t, \quad
    \kappa_t = \mathbf{1}[\,t-s\le\gamma\,]\;\kappa(x_t; p_t, q_t). \nonumber
\end{align}
Here $s$ is the first position of the block holding $x_{t-1}$, so $x_t$ is a draft only while that block holds at most $\gamma$ tokens. Once it holds $\gamma+1$ tokens (its first token and $\gamma$ accepted drafts), $\kappa_t=0$ and the start at $t$ is forced, with factor $1-\kappa_t=1$. Any partition with a longer generated block thus gets $K_q=0$. At the first generated token no draft is made either, so $\kappa_t=0$ there, and the prompt's blocks, fixed by the prefill, have $K_q=1$.

Over the whole text, $K_q(\mathcal{G}\mid x_{1:T})=\prod_g K_q(\bX_g\mid\bX_{<g},\bH_{<g})$ is the probability that the accept-reject coin flips produce the partition $\mathcal{G}$ on the text $x_{1:T}$, so for each fixed text it is a distribution over partitions. Only the text is output, so \textbf{speculative decoding samples the mixture of Eq.~\eqref{eq:spec-mixture}}, a sum over the set $\mathcal{P}$ of all partitions of the text,
\begin{equation*}
    p_q(x_{1:T}) = \sum_{\mathcal{G}\in\mathcal{P}} K_q(\mathcal{G}\mid x_{1:T})\,p(x_{1:T}\mid\mathcal{G}) = \mathbb{E}_{\mathcal{G}\sim K_q(\cdot\mid x_{1:T})}\big[p(x_{1:T}\mid\mathcal{G})\big].
    \tag{\ref{eq:spec-mixture}}
\end{equation*}
The mixture does not factor per token, since $p_t$ and $q_t$ depend on the whole partition of the prefix.

\subsection{Measuring the Mixture}\label{app:spec-dist-measure}
We want the loss of $p_q$, and its KL from serial decoding, on held-out text. A teacher-forced pass over a text in one partition gives only one term $p(x_{1:T}\mid\mathcal{G})$ of the sum in Eq.~\eqref{eq:spec-mixture}. With greedy drafts, which our 897M measurements use, that term is the whole sum.

\paragraph{With greedy drafts, teacher forcing is exact.}
With $q_t=\delta_{d_t}$, $d_t$ the drafter's most likely token, $\kappa(v;p_t,\delta_{d_t})=\mathbf{1}[v=d_t]$, so a block continues exactly when the written token matches the draft. The partition is then a function $\hat{\mathcal{G}}(x_{1:T})$ of the text, and $p_q(x_{1:T})=p\big(x_{1:T}\mid\hat{\mathcal{G}}(x_{1:T})\big)$. \textbf{One teacher-forced pass under the partition the drafter's matches induce thus gives the sampler's exact likelihood of a text.}

\paragraph{With sampled drafts, teacher forcing gives bounds.}
The sum no longer collapses, but \textbf{teacher-forced passes still bound the sampler's loss and its KL from serial decoding}. Since $K_q(\cdot\mid x_{1:T})$ is a distribution, Jensen's inequality gives
\begin{equation}
    -\log p_q(x_{1:T}) \le \mathbb{E}_{\mathcal{G}\sim K_q(\cdot\mid x_{1:T})}\big[-\log p(x_{1:T}\mid\mathcal{G})\big],
\end{equation}
with slack $\mathrm{KL}\big(K_q(\cdot\mid x_{1:T})\,\|\,p_q(\mathcal{G}\mid x_{1:T})\big)$, the gap between the coin flips' distribution over partitions and the posterior, which also weights each partition by its likelihood. The right side is a teacher-forced loss, where acceptance tests run on the given text draw $\mathcal{G}$ and the text is then scored under it.

For the gap to serial decoding, let $\mathcal{G}_1$ put every token in its own block, $p_1=p(\cdot\mid\mathcal{G}_1)$, and $p_t^{\mathcal{G}}$ the model's distribution at $t$ under $\mathcal{G}$. Pair $p_1$ with the same kernel, $Q(x_{1:T},\mathcal{G})=p_1(x_{1:T})\,K_q(\mathcal{G}\mid x_{1:T})$, whose text marginal is $p_1$, just as that of $p_q(x_{1:T},\mathcal{G})$ is $p_q$. Marginalizing cannot increase KL, and $K_q$ cancels in the ratio, so
\begin{equation}
    \mathrm{KL}(p_1\,\|\,p_q) \le \mathbb{E}_{Q}\left[\log\frac{p_1(x_{1:T})}{p(x_{1:T}\mid\mathcal{G})}\right] = \mathbb{E}_{x\sim p_1,\ \mathcal{G}\sim K_q(\cdot\mid x)}\sum_t \mathrm{KL}\big(p_t^{\mathcal{G}_1}\,\|\,p_t^{\mathcal{G}}\big).
\end{equation}
The last step is the chain rule, as $p_t^{\mathcal{G}}$ depends on $\mathcal{G}$ only through the blocks before $t$, which under $Q$ depend only on $x_{<t}$, while $x_t\sim p_t^{\mathcal{G}_1}$. The right side is the per-token KL of a teacher-forced pass on samples from serial decoding. Both bounds are equalities for greedy drafts, where $K_q(\cdot\mid x_{1:T})$ is a point mass.

\paragraph{What we report.} The loss is our main measure. At 897M we teacher-force held-out text in fixed blocks or in the blocks of greedy drafts, so the loss is exactly the sampler's, and the KL from serial decoding is given by the per-token terms above, computed on held-out text rather than on samples from serial decoding. On web text, the loss under speculative decoding uses one simulated layout that no drafter produced (Appendix~\ref{app:setup}). The web-text KL in the appendix tables uses sampled drafts and computes the sampler's next-token distribution itself, averaged over the token's possible positions in the round. With the context before each round computed token by token, this is exact. With the context as decoded, we approximate it by drawing once per text which positions were drafts.

\section{Evaluation Setup and Per-Benchmark Results}\label{app:setup}
\paragraph{Web-text ablations} The pretraining ablations below share one evaluation. Loss is the cross-entropy in bits per byte on held-out web text, teacher-forced. The first 1,024 tokens of a document are a prompt, prefilled in one plain pass unless stated otherwise, and the next 769 tokens are scored, decoded serially or in a decoding layout. \emph{Dynamic blocks} are those the 74M transformer's greedy drafts give when checked against the text, at most 5 tokens per block. The \emph{speculative-decoding layout} simulates speculative decoding. It is drawn in advance and is the same for every model, each verified position followed by a run of 0--4 drafts with probabilities .33/.22/.14/.10/.22 (62\% drafts). KL is measured on other rows, 512 held-out rows of 2,048 tokens with several documents each. It is the KL from the same model's serial decoding to teacher-forced speculative sampling ($\gamma{=}4$, drafts from the 74M transformer at every size), in $10^{-3}$ nats per token. Every run is one seed, branched from the same pretrained transformer of its size; paired seed noise on gaps between runs is about $1$--$2\times10^{-4}$ bits per byte. Sizes are the transformer's total parameters, embeddings included.

\paragraph{Accuracy and solution length} Table~\ref{tab:main-sft} gives each fine-tuned model's accuracy by benchmark. Solutions end at the end token or after 1,024 tokens. As a sanity check, every model and decoding writes solutions of similar length.

\begin{table}[H]
\centering
\small
\begin{tabular}{lllccccc}
\toprule
Size & Model & Decoding & GSM8K & OpenMath & MATH-500 & Compute/tok.\,$\downarrow$ & Length \\
\midrule
196M & Transformer & serial & 26.1 & 44.0 & 19.6 & 1 & 1.00 \\
 &  & speculative & 26.1 & 44.0 & 19.6 & 1.31 & 0.99 \\
\cmidrule(l){2-8}
 & FBT & serial & 29.0 & 51.0 & 24.8 & 1 & 0.93 \\
 &  & speculative & 21.8 & 37.6 & 12.6 & 1.27 & 1.03 \\
 &  & + pipelined correction & 29.6 & 50.5 & 20.4 & 2.14 & 0.93 \\
\cmidrule(l){2-8}
 & Block FBT & serial & 30.2 & 48.9 & 23.4 & 1 & 0.95 \\
 &  & speculative & 28.8 & 49.4 & 18.6 & 1.28 & 0.96 \\
\midrule
897M & Transformer & serial & 48.7 & 71.1 & 29.4 & 1 & 1.00 \\
 &  & speculative & 48.7 & 71.1 & 29.6 & 1.21 & 1.01 \\
\cmidrule(l){2-8}
 & FBT & serial & 50.0 & 72.4 & 34.8 & 1 & 0.99 \\
 &  & speculative & 46.8 & 67.4 & 28.0 & 1.20 & 0.98 \\
 &  & + pipelined correction & 50.0 & 74.7 & 34.0 & 2.04 & 0.98 \\
\cmidrule(l){2-8}
 & Block FBT & serial & 50.4 & 73.2 & 34.0 & 1 & 0.98 \\
 &  & speculative & 48.2 & 71.9 & 31.8 & 1.20 & 0.97 \\
\bottomrule
\end{tabular}
\caption{Accuracy (\%) of the fine-tuned models with greedy decoding. Speculative decoding takes at most 4 drafts per block, as at the right end of Figure~\ref{fig:tradeoff-sft}a and~b. Compute per token is the number of positions the model computes per output token, averaged over the three tasks, so serial decoding is 1 and lower is cheaper. It leaves out the drafter. Length is the total length of the greedy solutions over the three tasks, relative to the same-size transformer with serial decoding. One standard error of accuracy is at most 2.1 points. Decoding speed is in Figure~\ref{fig:tradeoff-sft}c.}
\label{tab:main-sft}
\end{table}

\begin{figure}[H]
\centering
\includegraphics[width=\linewidth]{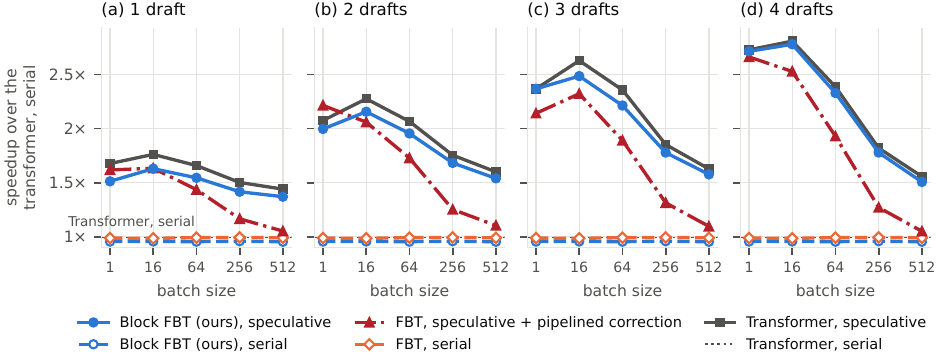}
\caption{\textbf{Block FBT speeds up about as much as the transformer at every number of drafts, while pipelined correction slows FBT at large batch sizes.} Figure~\ref{fig:tradeoff-sft}d with (a) 1 to (d) 4 drafts per block: GPU-time throughput of the 897M fine-tunes on one H100 relative to the transformer's serial decoding at the same batch size, timed on GSM8K prompts until the first sequence in the batch has 128 tokens. FBT's speculative decoding is shown only with pipelined correction, which adds about 0.9, 1.6, 2.2, and 2.7 positions per forward at 1 to 4 drafts.}
\label{fig:speed-by-drafts}
\end{figure}

\paragraph{Speed by number of drafts} Figure~\ref{fig:speed-by-drafts} repeats Figure~\ref{fig:tradeoff-sft}d with 1 to 4 drafts per block. With 2 to 4 drafts, Block FBT's speculative decoding stays within about 6\% of the transformer's at every batch size, and with 1 draft within 10\%. FBT's pipelined correction adds positions to every forward pass, so its throughput falls to 1.05--1.10 times the transformer's serial decoding at batch size 512 regardless of the number of drafts. At large batch sizes fewer drafts are about as fast, and at batch size 512 Block FBT with 2 drafts runs at 1.54 times the transformer's serial decoding, against 1.51 with 4. FBT's dip at 3 drafts and batch size 1 comes from its single prompt, which accepts fewer drafts there (2.8 tokens per forward, against 3.1 at larger batches).

\section{From Standard FBT to Block FBT}\label{app:gain-breakdown-full}
Table~\ref{tab:gain-breakdown-full} adds Block FBT's changes to standard FBT one at a time, in runs A--G pretrained on web text at 74M, 126M, and 196M (C and D at 74M and 196M only). Run F lets later blocks read the drafts' latents once the block is verified, while the drafts themselves read nothing (backfilling). We report the loss after a 1,024-token plain prompt, with serial decoding and in a fixed speculative-decoding layout, and the KL from the model's own serial decoding. A lower KL is not a goal in itself, since a model that makes no use of the latents its drafts lack has no KL, like the transformer.

\begin{table}[t]
\centering
\small
\begin{tabular}{rllcccc}
\toprule
 & & & Serial decoding & \multicolumn{3}{c}{Speculative decoding} \\
\cmidrule(lr){4-4}\cmidrule(lr){5-7}
 & Model & Change & Loss & Loss & KL & KL, context exact \\
\midrule
\multicolumn{7}{l}{\textit{74M}} \\
A & FBT                         & ---                        & .9429 & .9462 & 15.7 & 7.3 \\
B & FBT, latent attention       & A + latent attention       & .9424 & .9458 & 13.5 & 5.3 \\
C & FBT, random blocks          & A + random blocks          & .9448 & .9459 & 10.3 & 4.0 \\
D & FBT, last latent            & C + drafts fed last latent & .9450 & .9461 &  3.2 & 1.3 \\
E & Block FBT, no reads         & C + latent attention       & .9441 & .9457 &  8.6 & 2.6 \\
F & Block FBT, backfilling only & E + backfilling            & .9441 & .9456 & 10.3 & 3.0 \\
G & Block FBT                   & F + drafts read latents    & .9438 & .9448 &  3.3 & 1.3 \\
\midrule
\multicolumn{7}{l}{\textit{126M}} \\
A & FBT                         & ---                        & .8768 & .8797 & 13.2 & 5.9 \\
B & FBT, latent attention       & A + latent attention       & .8763 & .8792 & 10.6 & 3.6 \\
E & Block FBT, no reads         & C + latent attention       & .8778 & .8793 &  6.5 & 1.7 \\
F & Block FBT, backfilling only & E + backfilling            & .8776 & .8791 &  8.0 & 2.0 \\
G & Block FBT                   & F + drafts read latents    & .8774 & .8784 &  2.6 & 0.9 \\
\midrule
\multicolumn{7}{l}{\textit{196M}} \\
A & FBT                         & ---                        & .8252 & .8283 & 13.7 & 5.8 \\
B & FBT, latent attention       & A + latent attention       & .8248 & .8276 & 10.5 & 3.3 \\
C & FBT, random blocks          & A + random blocks          & .8269 & .8279 &  8.6 & 2.6 \\
D & FBT, last latent            & C + drafts fed last latent & .8271 & .8280 &  2.4 & 0.9 \\
E & Block FBT, no reads         & C + latent attention       & .8262 & .8277 &  6.0 & 1.6 \\
F & Block FBT, backfilling only & E + backfilling            & .8262 & .8275 &  7.5 & 1.8 \\
G & Block FBT                   & F + drafts read latents    & .8259 & .8269 &  2.5 & 0.9 \\
\bottomrule
\end{tabular}
\caption{Runs A--G add Block FBT's changes to standard FBT one at a time, on web text. The Change column gives the run each one builds on and what it adds. Loss is in bits per byte. KL, in $10^{-3}$ nats per token, is from the model's own serial decoding under teacher-forced speculative sampling, with the context before each block as decoded or computed token by token (context exact).}
\label{tab:gain-breakdown-full}
\end{table}

\section{Choice of Training Blocks}\label{app:fixed-blocks}
Our web-text ablations train Block FBT on random blocks, with each document drawing $p\sim U(0,1)$ and each position continuing its block as a draft with probability $p$. We try three alternatives with the recipe otherwise unchanged, and evaluate every model in every block layout. Table~\ref{tab:fixed-blocks} compares training in fixed blocks of $k$, where the first of every $k$ positions is fed its latent and the rest are drafts. Table~\ref{tab:drop-rate} compares training on fewer drafts, drawing $p$ from $U(0,m)$ with $m=\frac{1}{2}$ or $\frac{1}{4}$, and, in fine-tuning, placing the drafts where a drafter would.

\paragraph{Fixed blocks} A model trained in fixed blocks does best in blocks near its own size, where it beats random training by a little, and loses more the further a layout is from the one it trained in. Random training stays within about $0.6\times10^{-3}$ bits per byte of the best model in every layout and at every size.

Decoding in fixed blocks also takes more forward passes, since a rejected draft costs a forward pass without ending the block. With the 74M transformer as the greedy drafter, which guesses about 40\% of the tokens here, fixed blocks of 2 to 16 decode 1.25--1.61 tokens per forward, and dynamic blocks of at most 5 decode 1.64. So at 74M, the random model in dynamic blocks beats every model decoded in its own fixed blocks of 4 or more, at more tokens per forward. Only blocks of 2 do better, at 1.25 tokens per forward.

\begin{table}[H]
\centering
\small
\begin{tabular}{llcccccc}
\toprule
 & & & \multicolumn{4}{c}{Fixed blocks of} & Dynamic blocks \\
\cmidrule(lr){4-7}
Size & Trained in & Serial & 2 & 4 & 8 & 16 & of at most 5 \\
\midrule
74M & Random blocks & .9438 & .9444 & .9450 & .9457 & .9463 & .9441 \\
    & Fixed blocks of 2    & \textbf{.9432} & \textbf{.9438} & .9450 & .9464 & .9475 & \textbf{.9436} \\
    & Fixed blocks of 4    & .9441 & .9444 & \textbf{.9448} & \textbf{.9456} & .9463 & .9443 \\
    & Fixed blocks of 8    & .9449 & .9451 & .9452 & \textbf{.9456} & \textbf{.9460} & .9450 \\
    & Fixed blocks of 16   & .9455 & .9455 & .9456 & .9458 & \textbf{.9460} & .9455 \\
    & Transformer          & .9471 & .9471 & .9471 & .9471 & .9471 & .9471 \\
\midrule
126M & Random blocks & .8774 & .8779 & .8786 & .8793 & \textbf{.8798} & .8777 \\
     & Fixed blocks of 2    & \textbf{.8772} & \textbf{.8776} & .8787 & .8800 & .8810 & \textbf{.8775} \\
     & Fixed blocks of 4    & .8779 & .8781 & \textbf{.8785} & \textbf{.8792} & .8799 & .8780 \\
     & Transformer          & .8805 & .8805 & .8805 & .8805 & .8805 & .8805 \\
\midrule
196M & Random blocks & .8259 & .8265 & .8272 & \textbf{.8278} & \textbf{.8283} & .8261 \\
     & Fixed blocks of 2    & \textbf{.8255} & \textbf{.8261} & .8272 & .8288 & .8301 & \textbf{.8258} \\
     & Fixed blocks of 4    & .8264 & .8266 & \textbf{.8271} & \textbf{.8278} & .8286 & .8265 \\
     & Transformer          & .8291 & .8291 & .8291 & .8291 & .8291 & .8291 \\
\bottomrule
\end{tabular}
\caption{Bits per byte on web text of Block FBT trained in random blocks or in fixed blocks of $k$, in each decoding layout. The lowest loss per layout and size is in bold.}
\label{tab:fixed-blocks}
\end{table}

\paragraph{Fewer drafts} Drawing $p$ from $U(0,m)$ recovers part of the serial loss that random blocks cost, about half at $m=\frac{1}{2}$ and three quarters at $m=\frac{1}{4}$, where it matches FBT (run A in Table~\ref{tab:gain-breakdown-full}). But the drafts are also what keep longer blocks cheap. At $m=\frac{1}{4}$ the speculative-decoding layout is already worse than with the default, and in fixed blocks of 8 the model falls behind even the one trained without random blocks. The rate thus moves Block FBT along the trade-off between serial and speculative loss rather than escaping it. With one seed per run, differences are good to about $\pm0.3\times10^{-3}$ bits per byte.

\begin{table}[H]
\centering
\small
\setlength{\tabcolsep}{4.5pt}
\begin{tabular}{llccccccc}
\toprule
 & & Mean & & \multicolumn{3}{c}{Fixed blocks of} & Dynamic blocks & Speculative \\
\cmidrule(lr){5-7}
Size & Trained with & block & Serial & 2 & 4 & 8 & of at most 5 & layout \\
\midrule
\multicolumn{9}{l}{\emph{Pretrained on web text}} \\
74M & $p\sim U(0,1)$           & 2.00 & .9438 & .9444 & .9450 & .9457 & .9441 & .9448 \\
    & $p\sim U(0,\frac{1}{2})$ & 1.33 & .9430 & .9439 & .9451 & .9464 & .9435 & .9447 \\
    & $p\sim U(0,\frac{1}{4})$ & 1.14 & .9428 & .9440 & .9457 & .9474 & .9435 & .9451 \\
    & No random blocks         & 1.00 & .9424 & .9450 & .9465 & .9472 & .9437 & .9458 \\
\cmidrule(l){1-9}
196M & $p\sim U(0,1)$           & 2.00 & .8259 & .8265 & .8272 & .8278 & .8261 & .8269 \\
     & $p\sim U(0,\frac{1}{2})$ & 1.33 & .8253 & .8262 & .8273 & .8285 & .8258 & .8269 \\
     & $p\sim U(0,\frac{1}{4})$ & 1.14 & .8251 & .8262 & .8279 & .8296 & .8257 & .8272 \\
     & No random blocks         & 1.00 & .8248 & .8268 & .8282 & .8290 & .8257 & .8276 \\
\midrule
\multicolumn{9}{l}{\emph{Fine-tuned on OpenMath}} \\
74M & $p\sim U(0,1)$                          & 1.99 & .2418 & .2424 & .2436 & .2450 & .2430 & -- \\
    & $p\sim U(0,1)$, capped                  & 1.83 & .2408 & .2414 & .2430 & .2462 & .2425 & -- \\
    & Drafter-placed, $s=0.58$                & 1.83 & .2400 & .2412 & .2444 & .2503 & .2419 & -- \\
    & $p\sim U(0,0.4)$, capped                & 1.25 & .2390 & .2407 & .2449 & .2509 & .2434 & -- \\
    & Drafter-placed, $s\sim U(0,\frac{1}{2})$ & 1.25 & .2387 & .2411 & .2460 & .2531 & .2431 & -- \\
    & No random blocks                        & 1.00 & .2380 & .2580 & .2859 & .3088 & .2773 & -- \\
\bottomrule
\end{tabular}
\caption{Bits per byte of Block FBT trained on different random blocks, in each decoding layout, with one seed per run. Mean block is the mean block size in training. Upper rows: pretrained on web text, with each document's draft probability $p$ drawn from $U(0,m)$; $p\sim U(0,1)$ is the default of the web-text ablations (run G of Table~\ref{tab:gain-breakdown-full}), and no random blocks is run B. Lower rows: fine-tuned at 74M and teacher-forced on 512 held-out OpenMath solutions, where capped blocks hold at most 4 drafts in a row, drafter-placed blocks are as in the text, dynamic blocks are the model's own drafter's, and the speculative layout was not measured.}
\label{tab:drop-rate}
\end{table}

\paragraph{Drafter-placed blocks} In fine-tuning we also place the drafts where a drafter would, so that they fall on tokens a drafter tends to guess. Token $x_t$ of a solution is a draft with probability $\min(1,\,s\,q_t)$, where $q_t$ is the probability that a frozen 74M transformer fine-tuned on the same data gives it, and runs of drafts are cut at 4, so blocks are at most 5 tokens as with 4 drafts per round. The lower rows of Table~\ref{tab:drop-rate} compare these at 74M with random blocks cut the same way at the same mean block size. These fine-tunes use the split before the held-out problems' other solutions were removed from training (Section~\ref{sec:setup}), so their loss is lower than in Section~\ref{sec:main-results}. At a mean block size of 1.83, drafter placement beats random placement under serial decoding and in dynamic blocks, but at a mean of 1.25 the benefit is gone. In fixed blocks of 4 and 8, which put drafts on hard tokens too, drafter placement is worse at either mean.

\section{Prefix Mixin Choice}\label{app:prefix-mixin}
In pretraining we keep a random prefix of each document in one block, prefilled in one plain pass, so that a prompt prefilled the same way at decoding is in distribution. Table~\ref{tab:prefix-share} varies the mean share of each document that this prefix takes, on top of the random blocks. These runs use an older Block FBT whose latent attention reads at the stack input instead of before layer 2, and we expect the takeaway to carry over. Without a prefix, a plain prompt is costly, and the cost grows with its length. A small share removes most of it, and each larger share gives up a little serial loss to protect longer prompts. The cost by prompt length is measured on 257 scored tokens. All our main results use a mean share of 1/2 for both FBT and Block FBT, which keeps the cost of a plain prompt under $0.5\times10^{-3}$ bits per byte at every prompt length we tested. Smaller shares lower the loss somewhat, but we did not tune the share, since the comparison only needs both models to use the same one.

\begin{table}[H]
\centering
\small
\begin{tabular}{llcccc}
\toprule
 & Prefix share & \multicolumn{2}{c}{Prompt with latents} & \multicolumn{2}{c}{Plain prompt} \\
\cmidrule(lr){3-4}\cmidrule(lr){5-6}
Size & (mean) & serial & speculative & serial & speculative \\
\midrule
74M  & none & .9411 & .9432 & .9477 & .9497 \\
   & 1/32 & .9414 & .9433 & .9431 & .9450 \\
   & 1/16 & .9416 & .9435 & .9428 & .9447 \\
   & 1/8  & .9420 & .9437 & .9428 & .9445 \\
   & 1/4  & .9429 & .9443 & .9433 & .9448 \\
   & 1/2  & .9444 & .9454 & .9445 & .9455 \\
\midrule
196M & none & .8243 & .8262 & .8336 & .8355 \\
   & 1/4  & .8253 & .8267 & .8257 & .8270 \\
   & 1/2  & .8267 & .8276 & .8267 & .8276 \\
\bottomrule
\end{tabular}

\vspace{0.6em}
\begin{tabular}{lcccccc}
\toprule
Prompt length (tokens) & 16 & 64 & 256 & 512 & 1,024 & 1,536 \\
\midrule
none & 0.34 & 0.86 & 2.96 & 5.27 & 10.72 & 16.16 \\
1/32 & 0.21 & 0.52 & 1.19 & 1.65 & 2.85 & 4.58 \\
1/16 & 0.17 & 0.47 & 0.95 & 1.28 & 2.07 & 3.29 \\
1/8  & 0.13 & 0.30 & 0.72 & 0.98 & 1.38 & 2.22 \\
1/4  & 0.07 & 0.19 & 0.46 & 0.59 & 0.87 & 1.32 \\
1/2  & $-0.05$ & $-0.08$ & 0.07 & 0.15 & 0.30 & 0.43 \\
\bottomrule
\end{tabular}
\caption{Prefix share in the older Block FBT, reading at the stack input. The upper table gives the loss with the prompt fed its latents or prefilled plain, and the continuation decoded serially or in the speculative layout. The lower one gives the cost of a plain prompt at 74M in the speculative layout by prompt length, in $10^{-3}$ bits per byte. Our main results use a mean share of 1/2.}
\label{tab:prefix-share}
\end{table}

\section{Alternative Block Feedback Schemes}\label{app:alt-src-dst-feedback}
Table~\ref{tab:block-schemes} compares ways of giving a block feedback at 74M, with every scheme trained from the same pretrained transformer with the same recipe. \emph{Skip-$k$} feeds position $t$ the latent of $t-k-1$, so it decodes $k+1$ tokens per forward exactly, and its serial decoding matches its own layout. \emph{First position only} and \emph{last latent} train on random blocks like Block FBT. The first position of a block is fed the latent before it, and the rest of the block is fed nothing or that same last latent. The \emph{pooled} schemes train in fixed blocks of 4 and feed every position of a block one summary of the block before, either its last latent, the mean of its latents, or a learned projection of all four. Their serial column pools the 4 latents before each position, outside their training layout. In block layouts, the drafts of the schemes trained with every position fed read nothing. The FBT variants add the latent to the input embedding, while Block FBT reads earlier latents by attention.

Training on random blocks matters most. Once drafts lack their latents, every scheme trained on random blocks loses far less than standard FBT. Among the schemes that feed one vector, the choice barely matters. Pooling the block before is no better than its last latent, and feeding drafts the last latent is no better than feeding them nothing. Skip-$k$ gives up most of FBT's gain even in its own layout. Block FBT is the best scheme in every block layout, and in dynamic blocks it keeps $3.0\times10^{-3}$ of the $4.2\times10^{-3}$ bits per byte that standard FBT gains over the transformer with serial decoding. Reading the latents before layer 2 rather than at the stack input helps in every layout with latents, at a small cost in the plain pass.

\begin{table}[H]
\centering
\small
\begin{tabular}{lcccc}
\toprule
 & & Dynamic blocks & Fixed blocks & No latents \\
Feedback scheme & Serial & of at most 5 & of 4 & (plain pass) \\
\midrule
Transformer (no feedback) & .9471 & .9471 & .9471 & .9471 \\
\midrule
\multicolumn{5}{l}{\textit{Trained with every position fed}} \\
Standard FBT ($\bh_{t-1}$) & \textbf{.9429} & .9446 & .9468 & .9481 \\
Skip-1 ($\bh_{t-2}$) & .9455 & .9467 & .9476 & .9476 \\
Skip-2 ($\bh_{t-3}$) & .9463 & .9469 & .9474 & .9474 \\
Skip-4 ($\bh_{t-5}$) & .9468 & .9470 & .9471 & .9473 \\
\midrule
\multicolumn{5}{l}{\textit{Trained in fixed blocks of 4, fed a summary of the block before}} \\
Last latent & .9453 & .9455 & .9461 & .9474 \\
Mean & .9458 & .9459 & .9462 & .9474 \\
Learned projection & .9453 & .9454 & .9462 & .9475 \\
\midrule
\multicolumn{5}{l}{\textit{Trained on random blocks}} \\
First position only & .9448 & .9451 & .9463 & .9472 \\
Last latent & .9450 & .9454 & .9463 & .9474 \\
Block FBT, stack input & .9444 & .9447 & .9456 & .9475 \\
Block FBT & .9438 & \textbf{.9441} & \textbf{.9450} & .9477 \\
\bottomrule
\end{tabular}
\caption{Bits per byte on web text of the block feedback schemes at 74M, in four decoding layouts. The lowest loss per decoding layout is in bold.}
\label{tab:block-schemes}
\end{table}

Table~\ref{tab:feed-layers} varies the two layers of the feedback, the layer the latent is fed into and the layer whose output it is. For Block FBT, feeding the latent into layer 2 is best at every size and for every source layer we tried. For FBT, layers 1 and 2 tie and layer 3 is worse. Taking the latent from below the last layer lowers the loss of both models but raises Block FBT's KL, and at 196M the gain levels off from the third-to-last layer on. We did not tune this either, and our main runs feed back the last layer's output for both FBT and Block FBT, as standard FBT does.

\begin{table}[H]
\centering
\small
\begin{tabular}{l@{\hspace{1.6em}}ccc@{\hspace{1.6em}}ccc@{\hspace{1.6em}}ccc}
\toprule
 & \multicolumn{3}{c}{Fed into layer 1} & \multicolumn{3}{c}{Fed into layer 2} & \multicolumn{3}{c}{Fed into layer 3} \\
\cmidrule(lr){2-4}\cmidrule(lr){5-7}\cmidrule(lr){8-10}
 & KL & serial & spec. & KL & serial & spec. & KL & serial & spec. \\
\midrule
\multicolumn{10}{l}{\textit{74M (6 layers), FBT on random blocks}} \\
Output of layer 6 & 10.4 & .9448 & .9460 & 7.6 & .9449 & .9460 & 5.4 & .9458 & .9464 \\
Output of layer 5 & 14.1 & .9437 & .9453 & 12.9 & .9434 & .9452 & \multicolumn{3}{c}{--} \\
Output of layer 4 & \multicolumn{3}{c}{--} & \multicolumn{3}{c}{--} & 9.2 & .9446 & .9460 \\
\midrule
\multicolumn{10}{l}{\textit{74M (6 layers), Block FBT}} \\
Output of layer 6 & 3.8 & .9444 & .9454 & 3.3 & .9438 & .9448 & 1.6 & .9451 & .9457 \\
Output of layer 5 & 5.9 & .9430 & .9444 & 5.2 & .9421 & .9435 & \multicolumn{3}{c}{--} \\
Output of layer 4 & \multicolumn{3}{c}{--} & \multicolumn{3}{c}{--} & 3.3 & .9433 & .9442 \\
\midrule
\multicolumn{10}{l}{\textit{126M (8 layers), Block FBT}} \\
Output of layer 8 & 3.2 & .8781 & .8790 & 2.6 & .8774 & .8784 & \multicolumn{3}{c}{--} \\
Output of layer 7 & \multicolumn{3}{c}{--} & 3.9 & .8760 & .8773 & \multicolumn{3}{c}{--} \\
\midrule
\multicolumn{10}{l}{\textit{196M (10 layers), Block FBT}} \\
Output of layer 10 & 3.3 & .8266 & .8276 & 2.5 & .8259 & .8269 & 2.0 & .8267 & .8275 \\
Output of layer 9 & 4.2 & .8258 & .8270 & 3.6 & .8247 & .8260 & 3.1 & .8253 & .8265 \\
Output of layer 8 & 4.5 & .8255 & .8267 & 4.0 & .8243 & .8257 & 3.5 & .8248 & .8261 \\
Output of layer 7 & \multicolumn{3}{c}{--} & 4.1 & .8242 & .8256 & \multicolumn{3}{c}{--} \\
Output of layer 6 & \multicolumn{3}{c}{--} & 3.7 & .8243 & .8256 & \multicolumn{3}{c}{--} \\
\bottomrule
\end{tabular}
\caption{Where the latent is fed in (column groups) and which layer's output it is (rows), on web text. As in Table~\ref{tab:gain-breakdown-full}, the measures are KL as decoded ($10^{-3}$ nats) and loss with serial decoding and in the speculative-decoding layout (bits per byte). FBT's drafts read nothing. Our main runs feed the last layer's output into layer 2.}
\label{tab:feed-layers}
\end{table}

\section{Composing with Predicted Draft Latents}\label{app:nextlat}
Another way to handle drafted positions is to give each one a substitute latent from the draft model, as done in Feedback Shortcut~\citep{huang2026feedbackshortcutspeculativedecoding}, much as NextLat~\citep{teoh2026nextlat} predicts a transformer's next latent from its current latent and the next token. We test two such methods, both of which replace a draft's missing latent with a state of the MTP heads. \emph{In-place} reads the heads' states as the drafts' latents in training too, with the heads trained in the loop. \emph{Noise training} feeds each draft its own latent plus noise (RMS 0.3) in training, and heads fitted afterwards supply the drafts' latents at decoding, either as the raw head state or mapped onto the latent by a learned map (state alignment, from Feedback Shortcut).
We apply both to FBT, trained with random blocks, and to Block FBT (Table~\ref{tab:draft-latents}).

\begin{table}[H]
\centering
\small
\begin{tabular}{lcccccc}
\toprule
 & \multicolumn{3}{c}{Loss (bits per byte)} & \multicolumn{3}{c}{KL ($10^{-3}$ nats)} \\
\cmidrule(lr){2-4}\cmidrule(lr){5-7}
 & 74M & 126M & 196M & 74M & 126M & 196M \\
\midrule
\multicolumn{7}{l}{\textit{FBT, random blocks}} \\
+ in-place                 & .9448 & .8785 & .8271 & 3.54 & 2.87 & 2.75 \\
+ noise, raw head states   & .9450 & .8788 & .8274 & 3.79 & 2.79 & 2.56 \\
+ noise, state alignment   & .9448 & .8788 & .8274 & 3.03 & 2.24 & 2.09 \\
\midrule
\multicolumn{7}{l}{\textit{Block FBT}} \\
alone                      & .9448 & .8784 & .8269 & 3.30 & 2.61 & 2.55 \\
+ in-place                 & .9443 & .8782 & .8267 & 3.03 & 2.25 & 2.21 \\
+ noise, raw head states   & .9448 & .8784 & .8271 & 4.17 & 2.93 & 2.96 \\
+ noise, state alignment   & .9446 & .8783 & .8270 & 3.34 & 2.56 & 2.68 \\
\bottomrule
\end{tabular}
\caption{Loss in the speculative-decoding layout and KL from the same model's serial decoding, for FBT with draft latents from the draft model and for Block FBT with and without them.}
\label{tab:draft-latents}
\end{table}

Block FBT alone matches FBT with in-place draft latents, without heads in the training loop. The two also combine. In-place draft latents on top of Block FBT lower the loss a little further, by more than run-to-run noise only at 74M, and lower the KL. Noise training with fitted heads adds nothing to Block FBT.

After fine-tuning on OpenMath at 74M, 126M, and 196M, the picture holds. These fine-tunes, like the drafter-placed ones in Appendix~\ref{app:fixed-blocks}, use the split before the held-out problems' other solutions were removed from training (Section~\ref{sec:setup}), so we compare them only with each other. In fixed blocks of 5 on held-out solutions, Block FBT with or without in-place heads and FBT with in-place heads come within $1.3\times10^{-3}$ bits per byte of each other at every size, while noise training with fitted heads is $2$--$5\times10^{-3}$ worse. Under greedy speculative decoding with 4 drafts, Block FBT with or without in-place heads loses at most 1.5 points of its accuracy under serial decoding, averaged over the three tasks, FBT with in-place heads at most 2.4, and FBT with noise training and fitted heads 2.3--3.7.

\end{document}